\documentclass{article}
\usepackage{amsmath,graphicx,mlspconf}
\usepackage{booktabs,tabularx,array}
\usepackage{algorithm}
\usepackage{algpseudocode}
\usepackage{xcolor}
\usepackage{amssymb}

\title{Robustness and Adaptation in Rotation-Based Subspace Tracking}
\name{Jack Basmaci, Kris Lokere}
\address{Harvard University}

\begin{document}

\maketitle

\begin{abstract}

Rotation-Based Subspace Tracking (RBST) is a recently proposed approach to streaming principal component analysis that augments gradient-based updates with a two-stage rotation update based on the Grassmann manifold. In this work, we improve RBST's computational efficiency through a low-rank formulation of its rotation updates and evaluate its performance against established subspace tracking algorithms, including Oja's subspace rule, GROUSE, and GRASTA. Using synthetic piecewise-stationary data streams, we evaluate convergence speed, steady-state subspace estimation accuracy, and robustness to outlier contamination across varying spectral configurations, angular separations, and contamination modes. Experimental results indicate that RBST achieves superior steady-state accuracy at the expense of slower adaptation under Gaussian and isotropic contamination conditions, while demonstrating substantial improvements in both convergence and estimation accuracy under structured contamination when robust modulation is enabled in linear data streams. Configuration comparisons reveal that disabling the rotation mechanism can improve performance in certain regimes, highlighting configuration-dependent trade-offs. Together, these findings identify conditions under which RBST offers advantages over established methods while demonstrating its sensitivity to rotation configuration and the underlying distribution geometry, particularly in nonlinear streams.
\end{abstract}
\begin{keywords}
Subspace tracking, streaming principal component analysis, robust estimation, Grassmann manifold, online learning
\end{keywords}

\newcommand{\cem}[1]{\textcolor{blue}{cem: #1}}
\section{Introduction}
\label{sec:intro}
Rotation-Based Subspace tracking is a method of online, robust kernel PCA introduced by Lokere and Fossaceca based on tracking the subspace directly on the Grassmann manifold with a two-step rotation procedure \cite{lokere2026}. This geometric representation provides a natural framework in which updates to the tracked subspace respect the geometry of the Grassmann manifold. While robust kernel PCA methods exist \cite{huang2011}, the added rotation procedure aims to add a second layer of alignment to both the incoming sample and current estimated subspace. In this work, we fill the benchmarking gap in \cite{lokere2026} by focusing on empirical comparisons between Grassmannian subspace tracking algorithms, specifically Grassmannian Rank-One Update Subspace Estimation (GROUSE) \cite{balzano2010} and Grassmannian Robust Adaptive Subspace Tracking Algorithm (GRASTA) \cite{JunHe2011}, alongside Oja's subspace rule \cite{oja1985} as a classical streaming PCA baseline, characterizing RBST's comparative performance on steady-state accuracy, robustness to outliers, and convergence time. 
\section{Mathematical Formulation of Rotation-Based Subspace Tracking}
\label{sec:mathematicalFormulation}
We summarize the mathematical formulation of RBST as introduced in \cite{lokere2026}. For additional theoretical background and a complete derivation, we refer the reader to the original work.
\subsection{Algorithm Overview}
Consider a stream of data samples $\mathbf{x}_t \in \mathbb{R}^D$ ($t = 1, 2, \ldots$), drawn from some underlying data generating process whose distribution may change. Each sample gets transformed by a nonlinear function $\Phi(\mathbf{x}_t)$ with an associated  kernel map $k(\cdot,\cdot)$, with reduced finite basis $\mathbf{U} = \{\mathbf{u}_1,\ldots, \mathbf{u}_M\}$, into an $M-$dimensional feature vector which acts as a finite approximation of the underlying Hilbert space:
\begin{equation}
\mathbf{h}_t = \Phi(\mathbf{x}_t) = \left[ k(\mathbf{u}_1, \mathbf{x}_t), \ldots, k(\mathbf{u}_M, \mathbf{x}_t) \right]^T
\label{eq:kernel_map}
\end{equation}

The estimated subspace at time $t$, $\mathbf{\Gamma}_t$ is represented by a $M \times d$ matrix whose $d$ orthonormal columns span the current estimated subspace. To evaluate the accuracy of our estimate, we use the (half) squared distance from the centered feature vector to the subspace:

\begin{equation}
z(\mathbf{h}_t, \boldsymbol{\mu}_t, \mathbf{\Gamma}_t) = \frac{1}{2} \left\| \left( \mathbf{I} - \mathbf{\Gamma}_t \mathbf{\Gamma}_t^T \right) (\mathbf{h}_t - \boldsymbol{\mu}_t) \right\|^2_{\mathcal{H}}
\label{eq:z_distance}
\end{equation}
where $\boldsymbol{\mu}_t$ is the feature-space mean. To reduce the influence of outliers, we minimize a monotonically increasing, concave, differentiable robust loss function $\Psi$ applied to $z$:

\begin{equation}
(\mathbf{\mu,\Gamma}) =
\mathop{\arg\min}\limits_{
    \substack{\mu,\Gamma\\
    \Gamma^\top\Gamma=I_d}
}
\sum_t \Psi(z(\mathbf{h_t,\mu,\Gamma})).
\label{eq:robust_objective}
\end{equation}

The derivative $\dot{\Psi}(z)$, which serves as a robust weighting function, acts as a per-sample weight that reduces how much far-away samples can affect the currently predicted subspace.

\subsection{Low-Rank Rotation-Based Updates}

Let $\mathbf{v},\mathbf{w}\in\mathbb R^M$ be two nonzero, linearly independent vectors defining the plane of rotation. We seek to rotate $\mathbf{v}$ toward $\mathbf{w}$ by a fraction $\alpha$ of their angular separation, such that

\begin{equation}
    \theta=\cos^{-1}\left(
\frac{\mathbf{v}^\top \mathbf{w}}{\|\mathbf{v}\|_2\|\mathbf{w}\|_2}
\right),\qquad \phi=\alpha\theta.
\label{eq:rotation_angle}
\end{equation}

Let $U=[\mathbf{q_1}\;\;\mathbf{q_2}]\in\mathbb R^{M\times2}$ be the orthonormal basis for the plane spanned by $\mathbf{v}$ and $\mathbf{w}$ (constructed using the Gram-Schmidt process). Rather than completing this basis in $\mathbb R^M$ and explicitly constructing the rotation matrix as in \cite{lokere2026}, we exploit the fact that the rotation acts as the identity on the orthogonal complement of this plane. The rotation operator admits the compact representation

\begin{align}
   \mathbf{A_\phi=I_M+U(R_\phi-I_2)U^\top}
\end{align}

where
\begin{equation}
    \mathbf{R_\phi}=
\begin{bmatrix}
\cos\phi&-\sin\phi\\
\sin\phi&\cos\phi
\end{bmatrix}.
\end{equation}

Consequently, the rotation of the estimated principal subspace $\Gamma\in\mathbb R^{M\times d}$ can be performed more efficiently as

\begin{equation}
\label{eq:rotation_matrix}
\mathbf{\Gamma}\leftarrow\mathbf{ \Gamma+U(R_\phi-I_2)(U^\top\Gamma)}
\end{equation}

This low-rank rotation formulation reduces the per-update time complexity of RBST from $\mathcal{O}(M^3+Md^2)$ to $\mathcal{O}(Md^2)$ without explicitly constructing the rotation matrix (Table~\ref{tab:complexity}).

We adopt the two-step rotation strategy of \cite{lokere2026}: Type I rotates the entire subspace equally toward an incoming observation, while Type II rotates the nearest basis vector toward the incoming observation, to encourage alignment of individual basis vectors with the principal directions of the data.

\begin{table}[ht!]
\centering
\caption{Per-observation computational complexity
under fully observed inputs. $M$ denotes the
feature-space dimension, $d$ the subspace dimension,
and $K$ the maximum number of ADMM iterations.
Feature-map evaluation is excluded.}
\label{tab:complexity}
\begin{tabular}{lcc}
\hline
\textbf{Algorithm} & \textbf{Time} & \textbf{Space} \\
\hline
Oja (QR)        & $\mathcal{O}(Md^2)$       & $\mathcal{O}(Md)$  \\
GROUSE          & $\mathcal{O}(Md)$         & $\mathcal{O}(Md)$  \\
GRASTA          & $\mathcal{O}(KMd)$        & $\mathcal{O}(Md)$  \\
RBST (naive)  & $\mathcal{O}(M^3+Md^2)$   & $\mathcal{O}(M^2)$ \\
RBST (low-rank) & $\mathcal{O}(Md^2)$       & $\mathcal{O}(Md)$  \\
\hline
\end{tabular}
\end{table}





\subsection{Robust Modulation}
To ensure that outliers do not disproportionately affect the subspace estimate, the rotation fraction $\alpha$ in \eqref{eq:rotation_angle} is scaled by the robust gradient weight, $\alpha_t = \alpha_0 \dot{\Psi}(z_t)$, where $\alpha_0$ is a hyperparameter specifying the base rotation fraction. In the current implementation, there are three choices for $\dot{\Psi}$:

\begin{equation}
    \dot{\Psi}_j(z) = \begin{cases}
        1 , & \text{For } j =0,\\
        \exp(-\beta z) & \text{For } j = 1,\\
        \frac{2}{1+\exp(\beta\max(0,z-\xi))} & \text{For } j = 2
    \end{cases}
\end{equation}
with hyperparameters $j$, the chosen weighting function, $\beta > 0$, the weighting decay rate, and $\xi \geq 0$, the residual threshold when $j = 2$.

\begin{algorithm}[H]
\caption{Rotation-Based Subspace Tracking (RBST)}
\label{alg:rbst}
\begin{algorithmic}[1]
\Require Data stream $\{\mathbf{x}_t\}$, subspace
dimension $d$, learning rates
$\eta_\mu,\eta_\lambda,\eta_\Gamma$,
rotation factor $\alpha_0$, weighting function $\dot{\Psi}_j$
\State Initialize $\boldsymbol{\mu}$, $\Gamma$, $\boldsymbol{\lambda}$
\For{$t=1,2,\ldots$}
    \State $\mathbf{h}_t \gets \Phi(\mathbf{x}_t)$
    \State $z_t \gets z(\mathbf{h}_t,\boldsymbol{\mu},\Gamma)$
    \State $\omega_t \gets \dot{\Psi}_j(z_t)$
    \State $\boldsymbol{\mu} \gets \boldsymbol{\mu}
    + \eta_\mu \omega_t(\mathbf{h}_t-\boldsymbol{\mu})$
    \State $\mathbf{w} \gets \mathbf{h}_t-\boldsymbol{\mu}$
    \State Update eigenvalue estimates $\boldsymbol{\lambda}$
    \State Reorder $\Gamma$ by descending eigenvalue estimates
    \State $\alpha_t \gets \alpha_0\omega_t$
    \State $i^* \gets \arg\max_i |\mathbf{w}^\top\gamma_i|$
    \State $\Gamma \gets \mathrm{Rotate}(\Gamma,\gamma_{i^*},
    \mathbf{w},\alpha_t)$
    \State $\mathbf{v} \gets \Gamma(\Gamma^\top\mathbf{w})$
    \State $\Gamma \gets \mathrm{Rotate}(\Gamma,\mathbf{v},
    \mathbf{w},\alpha_t)$
    \State Apply weighted gradient update to $\Gamma$
    \State Reorthonormalize $\Gamma$ via QR decomposition
    \State $\Gamma_t \gets \Gamma$
\EndFor
\end{algorithmic}
\end{algorithm}

\section{Experimental Methodology}
\label{sec:methodology}

To compare RBST with established subspace tracking algorithms, we performed trials comparing RBST against GROUSE, GRASTA, and Oja’s subspace rule across three performance criteria: convergence speed, robustness to outlier contamination, and steady-state subspace estimation accuracy on synthetic linear and nonlinear piecewise-stationary data streams, to evaluate linear and nonlinear kernel tracking.

\subsection{Linear Synthetic Data Generation Procedure}

Synthetic streams consisted of two stationary regimes with
$d$-dimensional principal subspaces embedded in $\mathbb{R}^D$.
We control spectral structure, principal angles, and outlier
contamination to evaluate tracking performance under
distributional shifts. Observations are generated as
\begin{equation}
    \mathbf{x}_t = B_{r(t)}\Lambda^{1/2}\mathbf{z}_t + \sigma\boldsymbol{\epsilon}_t
\end{equation}
where latent variables $\mathbf{z}_t \sim \mathcal{N}(\mathbf{0},I_d)$, noise $\boldsymbol{\epsilon}_t \sim \mathcal{N}(\mathbf{0},I_D)$
and variances $\Lambda = \operatorname{diag}(\lambda_1, \ldots, \lambda_d)$.

Our experiment configuration allows for both linear and geometric spectra with configurable maximum and minimum eigenvalues as parameters. For a linear spectrum:

\begin{equation}
    \lambda_i = \lambda_{\max} - \frac{i-1}{d-1}(\lambda_{\max} - \lambda_{\min}),
    \quad i = 1, \ldots,d
\end{equation}

For a geometric spectrum:

\begin{equation}
    \lambda_i = \lambda_{\max}\left(\frac{\lambda_{\min}}{\lambda_{\max}}\right)^{\frac{i-1}{d-1}}, 
    \quad i =1,\ldots, d
\end{equation}

Then, the orthonormal basis for the first regime, $B_1$, can be defined as:
\begin{equation}
    G_1 = B_1R_1, \quad G_1 \in \mathbb{R}^{D \times d}, \quad (G_1)_{ij} \sim \mathcal{N}(0,1)
\end{equation}

Where $B_1$ is obtained through QR decomposition. To set the angular separation of the two subspaces, the second orthonormal basis is defined as:

\begin{equation}
    B_2 = B_1\cos(\theta) + C\sin(\theta)
\end{equation}
with orthogonality constraints: $C^\top C = I_d$ , $B_1^\top C = 0_{d \times d}$.

To evaluate robustness to both unstructured and structured
contamination, we perturb incoming observations according to
\begin{equation}
    \tilde{x}_t = x_t + a b_t v_t,
    \qquad b_t \sim \operatorname{Bernoulli}(p_{\mathrm{outlier}}),
    \label{eq:contamination}
\end{equation}
where $a$ is the contamination magnitude and $v_t$ is a
unit vector determined by the contamination mode:
\begin{equation}
    v_t =
    \begin{cases}
        g_t / \|g_t\|_2, & m = \text{isotropic}, \\
        q_t g / \|g\|_2, & m = \text{fixed},
    \end{cases}
    \label{eq:contamination-direction}
\end{equation}
with $g_t,g \sim \mathcal{N}(0,I_D)$ and
$q_t \sim \operatorname{Uniform}\{-1,1\}$.
For isotropic contamination, $g_t$ is sampled independently
at each contaminated observation, whereas for fixed-direction
contamination, $g$ is sampled once per trial, introducing a
potentially competing covariance direction.
\subsection{Nonlinear Synthetic Data Generation}

For the nonlinear synthetic data streams, we retain the background noise and contamination procedures. We chose circles and moons as the geometries of our nonlinear domains. Rather than projecting Gaussian latent coefficients onto predefined linear subspaces, observations are sampled from two-dimensional nonlinear geometric distributions: concentric circles and interleaving moons. Let $s_t \in [0,1]$ be the parameter that controls the geometry of the current regime. Then for the circle distributions, we uniformly sample an angle and select one of two circles with regime-dependent radii:
\begin{align}
    r_1(s_t) &= 0.65 + 0.55s_t \\
    r_2(s_t) &= 1.8-0.2s_t
\end{align}

For the moon distributions, sample points along one of two semicircles with equal probability, then jointly rotate the centered moon distributions by:
\begin{equation}
    \theta(s_t) = \frac{\pi}{3}s_t.
\end{equation}

For regime transitions, we implement both gradual and abrupt regime changes. Let  $s_t = 0$ during the first regime. Then, for a gradual transition, we scale $s_t$ linearly through $0$ to $1$ throughout the second regime, and for an abrupt transition, we set $s_t = 1$ throughout the second regime. After noise and contamination of the input space, samples are mapped into an $M-$dimensional empirical feature space using a Gaussian RBF kernel:

\begin{equation}
k(\mathbf u_i,\mathbf x_t)=
\exp\left(
-\frac{\|\mathbf u_i-\mathbf x_t\|_2^2}{2\ell^2}
\right)
\label{eq:rbfkernel}
\end{equation}
where $\ell$ is the RBF kernel bandwidth. The fixed kernel dictionary is sampled uniformly from the square $[-2.6,2.6]^2$, and is used throughout each trial. Let $\mathbf{\mu}_t$ be the running mean of the kernel feature vectors. Then, each incoming observation is centered using the previous observation's running mean:
\begin{equation*}
\tilde{\mathbf h}_t=\mathbf h_t-\boldsymbol\mu_{t-1}
\end{equation*}
Each running mean is updated via 
\begin{equation*}
\boldsymbol\mu_t=
\boldsymbol\mu_{t-1}
+\rho(\mathbf h_t-\boldsymbol\mu_{t-1})
\end{equation*}
where $\rho$ is the mean update rate. Finally, rather than having a known, fixed ground-truth subspace for each regime, we employ a reference subspace estimation procedure. First we generate independent, uncontaminated samples at $K$ equally spaced values of $s$. Then, we apply the same kernel map as (\ref{eq:rbfkernel}) and calculate the leading $d$ eigenvectors via the empirical covariance matrix of the reference kernel features. We evaluate the tracking accuracy against the reference subspace corresponding to the nearest discretized regime state. Additionally, unlike the linear experiments, the eigenvalue spectrum is determined by the nonlinear distribution and kernel mapping.
The experimental parameters are given in Table~\ref{tab:experimental-parameters}.
\begin{table}[H]
\centering
\caption{Experimental parameter settings.}
\label{tab:experimental-parameters}
\small
\setlength{\tabcolsep}{3pt}
\renewcommand{\arraystretch}{1.05}
\begin{tabularx}{\columnwidth}{@{}Xcc@{}}
\toprule
\textbf{Parameter} & \textbf{Linear} & \textbf{Nonlinear} \\
\midrule
Input dimension $D$ & 100 & 2 \\
Subspace dimension $d$ & 10 & 5 \\
$T_{\mathrm{pre}}, T_{\mathrm{post}}$ & 10000 & 10000 \\
Noise $\sigma$ & 0.1 & 0.05 \\
$p_{\mathrm{outlier}}$ & $\{0,0.1\}$ & $\{0,0.1\}$ \\
Outlier magnitude $a$ & $\{5,10\}$ & $\{1,3\}$ \\
Contamination mode & \multicolumn{2}{c}{Isotropic, fixed} \\
Transition type & Abrupt & Both \\
Recovery threshold & 0.1 & 0.1 \\
Persistence & 20 & 20 \\
\midrule
\multicolumn{3}{l}{\textit{Linear parameters}} \\
Development angles $\theta$ 
    & \multicolumn{2}{c}{$45^\circ,75^\circ$} \\
Evaluation angles $\theta$ 
    & \multicolumn{2}{c}{$15^\circ,45^\circ,75^\circ$} \\
Spectrum type & \multicolumn{2}{c}{Geometric} \\
$P_{\mathrm{signal}}$ & \multicolumn{2}{c}{35} \\
Spectral sweep $\kappa$ 
    & \multicolumn{2}{c}{$1,2.5,5,10,20$} \\
\midrule
\multicolumn{3}{l}{\textit{Nonlinear parameters}} \\
Dataset & -- & Circles, moons \\
Feature dimension $M$ & -- & 32 \\
Kernel bandwidth $\ell$ & -- & 0.6 \\
Mean update rate $\rho$ & -- & 0.01 \\
Reference states $K$ & -- & 21 \\
Reference samples $N_{\mathrm{ref}}$ & -- & 20000 \\
\bottomrule
\end{tabularx}
\end{table}
\subsection{Evaluation Metrics}

We evaluate subspace estimation accuracy using the chordal
distance \cite{Conway01011996,Edelman1998}, normalized by $\sqrt{d}$ to obtain a distance bounded between zero and one. Let G be the Grassmann manifold $\operatorname{Gr}(d,D)$, let $B_{\mathrm{true}}$ be the ground truth orthonormal basis of the current regime and let $B_{\mathrm{pred}}$ be the predicted orthonormal basis. Let
\begin{equation}
 \theta_i = \arccos\!\left(\sigma_i\!\left(B_{\mathrm{true}}^{\mathsf{T}}B_{\mathrm{pred}}\right)\right), \qquad i=1,\ldots,d   
\end{equation}
where $\sigma_i$ are the singular values of the matrix product $B_{\mathrm{true}}^{\mathsf{T}}B_{\mathrm{pred}}$. Then, the \textbf{normalized chordal Grassmann distance} is defined as:

\begin{equation}
 d_{\mathrm{NC}}\!\left(B_{\mathrm{true}},B_{\mathrm{pred}}\right) = \sqrt{\frac{1}{d}\sum_{i=1}^{d}\sin^2\!\left(\theta_i\right)}   
\end{equation}

Smaller values of $d_{\mathrm{NC}}$ indicate greater
subspace alignment. Recovery and steady-state metrics
are evaluated for abrupt transitions, while gradual
transitions are evaluated using mean tracking error.
Table~\ref{tab:performance-criteria} summarizes our
evaluation criteria.

\begin{table}[!ht]
\centering
\caption{Performance Criteria}
\label{tab:performance-criteria}
\small
\setlength{\tabcolsep}{3pt}
\renewcommand{\arraystretch}{1.08}
\begin{tabularx}{\columnwidth}{@{}>{\raggedright\arraybackslash}p{0.31\columnwidth}>{\raggedright\arraybackslash}X@{}}
\toprule
\textbf{Criterion} & \textbf{Implementation} \\
\midrule
Convergence time & First occurrence of distance below 0.1 for 20 consecutive samples following the regime transition \\
Mean restricted recovery time & Mean convergence time across trials, assigning $T_{\mathrm{post}}+1$ to trials that fail to converge \\
Convergence success rate & Proportion of trials satisfying the convergence criterion \\
Steady-state accuracy & Mean distance over the final 25\% of samples of the second regime \\
Mean tracking error & Mean distance over all samples of the second regime \\
Outlier robustness & Performance degradation across contamination probabilities, magnitudes, and modes \\
\bottomrule
\end{tabularx}
\end{table}
\subsection{Experiment Protocol}

Our experimental protocol consisted of two stages:

\subsubsection{Phase~I: Hyperparameter Selection}

In order to facilitate a fair comparison between each algorithm, we first select the Pareto-optimal algorithm configuration given each experimental scenario. First, we construct an algorithm-specific hyperparameter grid for each algorithm. Then, we evaluate every configuration across multiple development trials within each experimental scenario. We use identical data-generation seeds across configurations to ensure comparable experimental conditions. For linear experiments, we perform hyperparameter selection at principal angles of 45 and 75 degrees, aggregating performance across both angles. We then compute the mean steady-state error and mean restricted recovery time for each configuration. Next, we construct a Pareto frontier independently for each algorithm using these two objectives.
A configuration $c_i$ dominates another configuration $c_j$ if
\begin{equation}
    E(c_i)\leq E(c_j),\qquad
R(c_i)\leq R(c_j)
\end{equation}
with at least one strict inequality, where $E(c)$ and $R(c)$ 
denote the mean steady-state error and mean restricted 
recovery time, respectively. The Pareto-optimal set is then
\begin{align}
    \mathcal P=\{c\in\mathcal C:
\nexists\,c'\in\mathcal C\text{ that dominates }c\}.
\end{align}
All nondominated configurations advance to Phase II. 


\subsubsection{Phase~II: Comparative Evaluation}
The Pareto-optimal configurations identified in Phase I are evaluated across independent held-out trials. For the linear experiments, we evaluate each configuration at principal angles of $15$, $45$, and $75$ degrees. Identical data generation seeds are used across algorithms and configurations, allowing for paired comparisons of algorithmic performance.

For statistical comparison, representative configurations are selected based exclusively on their development-stage performance. We employ paired bootstrap resampling to construct $95\%$ confidence intervals for differences in performance metrics between algorithms. By separating hyperparameter selection from comparative evaluation, we mitigate selection bias and characterize the generalizability of each configuration to previously unseen data streams.

An additional sensitivity analysis was run to quantify the effects of spectral configuration. Let $\kappa = \frac{\lambda_{\text{max}}}{\lambda_{\text{min}}}$. We redistribute the variance across the principal directions by varying $\kappa \in \{1,2.5,5,10,20\}$ while leaving $\sum_i \lambda_i = 35$ fixed.

\section{Results}

All experiments were conducted using the parameters specified in Table \ref{tab:experimental-parameters}, following the two-phase evaluation protocol described in Section 3.4. Complete algorithm-specific hyperparameter grids and experimental configurations are provided in the accompanying repository \cite{basmaci2026rbstcode}.

\begin{table*}[t!]
\centering
\caption{Comparative performance across linear and nonlinear
data streams. Abrupt-transition results are reported as mean
steady-state error / mean restricted recovery time.
Gradual-transition results are reported as mean tracking error.
\textbf{Bold} values indicate the lowest observed value for each metric.
Daggers ($\dagger$) indicate configurations with rotation
updates disabled ($\alpha_0=0$).}
\label{tab:comparative_results}
\resizebox{\textwidth}{!}{%
\begin{tabular}{lcccccc}
\toprule
& \multicolumn{3}{c}{Baseline Algorithms}
& \multicolumn{3}{c}{RBST} \\
\cmidrule(lr){2-4}
\cmidrule(lr){5-7}
Condition & Oja & GROUSE & GRASTA
& $\dot{\Psi}_0$ & $\dot{\Psi}_1$ & $\dot{\Psi}_2$ \\
\midrule

\multicolumn{7}{l}{\textbf{Linear -- Abrupt}} \\
Clean
& .0358 / \textbf{207}
& .0215 / 226
& .0301 / 414
& .0213 / 1084
& \textbf{.0208} / 1106
& .0211 / 1090 \\
Isotropic ($a=5$)
& .0688 / 800
& .0418 / 714
& .0336 / \textbf{527}
& .0268 / 1164
& .0252 / 1188
& \textbf{.0244} / 1171 \\
Isotropic ($a=10$)
& .1353 / 6113
& .0846 / 2310
& .0323 / \textbf{472}
& .0282 / 1208
& .0238 / 1221
& \textbf{.0237} / 1207 \\
Fixed ($a=5$)
& .3121 / 10001
& .3115 / 10001
& .2340 / 7271
& .3000 / 10001
& \textbf{.1228} / \textbf{4675}
& .2547 / 9178 \\
Fixed ($a=10$)
& .3153 / 10001
& .3143 / 10001
& .3178 / 9915
& .3113 / 10001
& .0248 / 1518
& \textbf{.0246} / \textbf{1305} \\
\midrule

\multicolumn{7}{l}{\textbf{Circles -- Abrupt}} \\
Clean
& \textbf{.0637} / \textbf{1627}
& .0905 / 2021
& .4386 / 10001
& .1444$\dagger$ / 8298
& .1445$\dagger$ / 7910$\dagger$
& .1365 / 7904$\dagger$ \\
Isotropic ($a=1$)
& \textbf{.1046} / 3823
& .1063 / \textbf{3457}
& .4532 / 10001
& .1975$\dagger$ / 9726$\dagger$
& .1887$\dagger$ / 9519$\dagger$
& .1519 / 8898 \\
Isotropic ($a=3$)
& \textbf{.0985} / 3786
& .1017 / \textbf{3294}
& .4694 / 10001
& .4292$\dagger$ / 10001$\dagger$
& .4468 / 10001
& .4379 / 10001 \\
Fixed ($a=1$)
& \textbf{.1119} / 4899
& .1147 / \textbf{3766}
& .4519 / 10001
& .2052$\dagger$ / 9789$\dagger$
& .1924$\dagger$ / 9705$\dagger$
& .1581$\dagger$ / 8803$\dagger$ \\
Fixed ($a=3$)
& \textbf{.1022} / 4712
& .1091 / \textbf{3476}
& .4740 / 10001
& .4341$\dagger$ / 10001$\dagger$
& .4347$\dagger$ / 10001$\dagger$
& .4412 / 10001 \\
\midrule

\multicolumn{7}{l}{\textbf{Circles -- Gradual}} \\
Clean
& .1630 & \textbf{.1600} & .4484
& .2342$\dagger$ & .2392$\dagger$ & .2342$\dagger$ \\
Isotropic ($a=1$)
& \textbf{.1736} & .1754 & .4650
& .2375$\dagger$ & .2389$\dagger$ & .2375$\dagger$ \\
Isotropic ($a=3$)
& \textbf{.1934} & .1943 & .5185
& .2772$\dagger$ & .2791$\dagger$ & .2772$\dagger$ \\
Fixed ($a=1$)
& \textbf{.1757} & .1776 & .4571
& .2395$\dagger$ & .2409$\dagger$ & .2395$\dagger$ \\
Fixed ($a=3$)
& \textbf{.1993} & .2002 & .4934
& .2837$\dagger$ & .2861$\dagger$ & .2837$\dagger$ \\
\midrule

\multicolumn{7}{l}{\textbf{Moons -- Abrupt}} \\
Clean
& .0328 / \textbf{733}
& \textbf{.0266} / 1331
& .4628 / 10001
& .0933 / 1019
& .0944 / 1082
& .0944 / 1079 \\
Isotropic ($a=1$)
& .0799 / \textbf{1136}
& \textbf{.0771} / 1679
& .4697 / 10001
& .1199 / 3326
& .1165 / 2812
& .1104 / 1962 \\
Isotropic ($a=3$)
& .2907 / 10001
& .2889 / 10001
& .3710 / 10001
& .2955$\dagger$ / 10001$\dagger$
& \textbf{.1926}$\dagger$ / \textbf{9950}$\dagger$
& .2617$\dagger$ / 10001$\dagger$ \\
Fixed ($a=1$)
& \textbf{.0972} / \textbf{1467}
& .1048 / 2215
& .4672 / 10001
& .1273 / 4927
& .1211 / 4230
& .1133 / 2536 \\
Fixed ($a=3$)
& .3194 / 10001
& .3181 / 10001
& .4755 / 10001
& .3088$\dagger$ / 10001$\dagger$
& \textbf{.2306}$\dagger$ / \textbf{9325}
& .2640$\dagger$ / 10001$\dagger$ \\
\midrule

\multicolumn{7}{l}{\textbf{Moons -- Gradual}} \\
Clean
& .0623 & \textbf{.0618} & .6050
& .1414 & .1384 & .1381 \\
Isotropic ($a=1$)
& .1522 & \textbf{.1459} & .4737
& .1674$\dagger$ & .1623$\dagger$ & .1529 \\
Isotropic ($a=3$)
& .3273 & \textbf{.3262} & .4354
& .3483$\dagger$ & .3479$\dagger$ & .3399$\dagger$ \\
Fixed ($a=1$)
& .1849 & .1781 & .5020
& .1850$\dagger$ & .1765$\dagger$ & \textbf{.1645} \\
Fixed ($a=3$)
& .3505 & .3511 & .5070
& .3575$\dagger$ & .3529$\dagger$
& \textbf{.3451}$\dagger$ \\
\bottomrule
\end{tabular}%
}

\vspace{2pt}
\begin{minipage}{\textwidth}
\footnotesize
Representative configurations are selected independently for
each metric using development-stage performance. Linear results
are aggregated across evaluation angles of $15^\circ$,
$45^\circ$, and $75^\circ$. All contaminated streams use
$p_{\mathrm{outlier}}=0.1$.
\end{minipage}
\end{table*}

\subsection{Numerical Results of Experiments}

As shown in Table \ref{tab:comparative_results}, RBST achieves the lowest steady-state error across all tested linear contamination conditions. Under severe fixed-direction contamination ($a=10$), RBST ($\dot{\Psi}_2$) achieves approximately 92\% lower steady-state error than GROUSE, with paired 95\% confidence intervals of $[-0.29173,-0.28706]$ for steady-state error and $[-8699.88,-8691.20]$ for restricted recovery time.

In the nonlinear experiments, Oja's subspace rule and GROUSE outperform RBST across all reported metrics on the circles dataset. However, on the moons dataset under abrupt transitions and severe isotropic and fixed-direction contamination, RBST ($\dot{\Psi}_1$) achieves lower steady-state error than GROUSE, with paired 95\% confidence intervals of $[-0.1013,-0.0914]$ and $[-0.1015,-0.0727]$, respectively. These improvements occur in configurations with rotation disabled. Under gradual transitions with fixed-direction contamination, RBST ($\dot{\Psi}_2$) achieves lower mean tracking error than the best-performing baseline, with paired 95\% confidence intervals of $[-0.0180,-0.0091]$ at $a=1$ and $[-0.0096,-0.0012]$ at $a=3$.

\begin{figure}[H]
    \centering
    \includegraphics[width=\columnwidth]
        {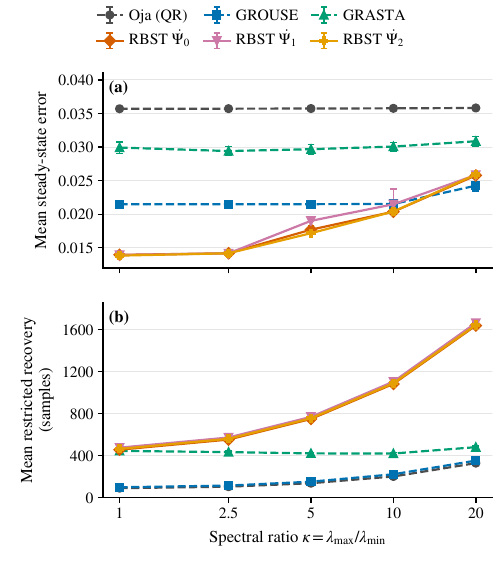}
    \caption{Sensitivity to the principal eigenvalue ratio
    $\kappa$ under constant total signal power
    ($P_{\mathrm{signal}}=35$).
    (a) Mean steady-state error.
    (b) Mean restricted recovery time.
    Configurations are selected independently for each metric
    using development-stage performance. Results are aggregated
    across 90 evaluation trials per configuration.
    Error bars denote pointwise 95\% bootstrap confidence
    intervals.}
    \label{fig:spectral_sensitivity}
\end{figure}

The spectral sensitivity analysis (Fig.~\ref{fig:spectral_sensitivity}) shows that RBST's comparative advantage in steady-state accuracy diminishes as $\kappa$ increases. The difference in steady-state error between unweighted RBST and GROUSE shifts from a paired 95\% confidence interval of $[-0.00757,-0.00750]$ at $\kappa=1$ to $[0.00042,0.00233]$ at $\kappa=20$. RBST's restricted recovery time also increases more substantially with $\kappa$ than that of the baseline algorithms.

\subsection{Discussion and Limitations}
Our findings characterize the trade-offs associated with RBST across varying contamination modes, spectral configurations, and nonlinear feature spaces. While robust modulation provides substantial advantages under structured contamination, the effectiveness of rotation-based updates appears dependent on the underlying data distribution. 

Several development-selected configurations in the nonlinear experiments disable rotation. This suggests that some gains are attributable to robust modulation rather than rotation-based updates. Nevertheless, under severe fixed-direction contamination on the moons dataset, a rotation-enabled RBST configuration
retains a 20.4\% improvement in steady-state error as compared to
GROUSE (paired 95\% CI: $[-0.0814,-0.0483]$).

A major limitation is that we did not perform a component-wise ablation study of RBST. Since several development-selected  configurations for nonlinear experiments disable rotation entirely, it is unclear which components or hyperparameters of RBST contribute the most to the chosen evaluation metrics.

The spectral sensitivity results further suggest that spectral structure plays an important role in determining RBST's comparative performance.

There is also a level of confounding spectral properties in the sensitivity analysis. Increasing $\kappa$ while maintaining constant total signal power simultaneously increases spectral inequality and decreases the boundary eigengap \cite{yu2015}. Their individual effects on tracking performance cannot be isolated.

Finally, while we tested RBST on synthetic datasets, future work could benchmark the algorithm across a variety of real world datasets with similar contamination schemes and/or nonlinearities.
\subsection{Conclusion}
In this work, we have provided empirical benchmarks of RBST against other established subspace trackers. We have identified scenarios where RBST exhibits a comparative advantage in terms of steady-state subspace tracking error in the presence of contamination or abrupt transitions.

Additionally, the low-rank formulation substantially decreases the computational complexity of the rotation-based update step. Future work might entail a component-wise ablation study of RBST's mechanisms, exploring additional influence functions for $\dot{\Psi}$, or an adaptive robust modulation mechanism \cite{Barron17}. 

\bibliographystyle{IEEEbib}
\bibliography{strings,refs}
\label{sec:ref}
\end{document}